\documentclass[preprint,12pt]{elsarticle}
\usepackage[utf8]{inputenc}
\usepackage[T1]{fontenc}
\usepackage{amsmath,amssymb}
\usepackage{graphicx}
\usepackage{booktabs}
\usepackage{tabularx}
\usepackage[section]{placeins}
\newcolumntype{Y}{>{\centering\arraybackslash}X}
\usepackage{caption}
\usepackage[hidelinks]{hyperref}
\usepackage{xcolor}
\newif\ifrevisionmarks \revisionmarksfalse
\ifrevisionmarks
  \newcommand{\rev}[1]{{\color{blue}#1}}
  \newcommand{\pending}[1]{{\color{red}[Pending P3.8: #1]}}
\else
  \newcommand{\rev}[1]{#1}
  \newcommand{\pending}[1]{}
\fi
\providecommand{\tightlist}{\setlength{\itemsep}{0pt}\setlength{\parskip}{0pt}}
\DeclareUnicodeCharacter{2212}{\ensuremath{-}}
\DeclareUnicodeCharacter{00B1}{\ensuremath{\pm}}
\DeclareUnicodeCharacter{00D7}{\ensuremath{\times}}
\DeclareUnicodeCharacter{03B7}{\ensuremath{\eta}}
\DeclareUnicodeCharacter{03BB}{\ensuremath{\lambda}}
\DeclareUnicodeCharacter{03C4}{\ensuremath{\tau}}
\DeclareUnicodeCharacter{2208}{\ensuremath{\in}}
\DeclareUnicodeCharacter{221E}{\ensuremath{\infty}}
\DeclareUnicodeCharacter{2264}{\ensuremath{\leq}}
\DeclareUnicodeCharacter{00B9}{\textsuperscript{1}}
\DeclareUnicodeCharacter{00B2}{\textsuperscript{2}}
\journal{Preprint}
\begin{document}
\begin{frontmatter}
\title{When does sequence alignment still matter? Exact coarse-to-fine alignment of repeated vehicle drives, from HOG to foundation-model descriptors}
\author[kfu]{A. H. Abdul Hafez\corref{cor1}}
\ead{aabdulhafiz@kfu.edu.sa}
\author[mutah]{Saed Alqaraleh}
\cortext[cor1]{Corresponding author}

\affiliation[kfu]{organization={Department of Computer Science, College of Computer Sciences and Information Technology, King Faisal University},city={Al-Ahsa},postcode={31982},country={Saudi Arabia}}
\affiliation[mutah]{organization={Department of Data Science and Artificial Intelligence, College of Information Technology, Mutah University},city={Karak},postcode={61710},country={Jordan}}
\begin{abstract}
Vehicles that repeat a route can localise a new drive by aligning it to a stored drive of that route. Foundation-model place-recognition descriptors now match single images across strong appearance change, raising the question of whether sequence alignment is still worth its cost. \rev{We revisit a minimum-cut formulation of this alignment, show that its energy is a chain, and minimise it exactly over the whole drive by dynamic programming at a coarse and a fine resolution.} On a year of drives along one Toronto route (Boreas), we compare it with single-frame matching, SeqSLAM and a tuned exact path search under night, rain, snow and seasonal change, with four descriptors from HOG to MegaLoc. The weaker the descriptor, the more alignment matters. With HOG our alignment places 89\% of frames within 25\,m, against 80\% for the path search and 42\% for single frames, and 67\% of night frames against 26\%. \rev{Solving whole drives instead of overlapping windows adds 13 to 15 points at night with HOG and ResNet-101, because windows break the coarse alignment at their seams.} MegaLoc matches 98\% of single images, but only 87\% and 93\% on two night drives in falling snow on a second route, where both exact alignments reach at least 98\%. In rain and seasonal change with weak descriptors, and with MixVPR in falling snow, the path search is as good or better. Aligning one drive takes 2--8\,s on two CPU threads.
\end{abstract}
\begin{highlights}
\item \rev{The minimum-cut energy is a chain, solved exactly over a whole drive}
\item \rev{Whole drives, not windows: +13 to 15 points at night with weak descriptors}
\item Four descriptors from HOG to MegaLoc, seven matchers, one protocol over a year
\item The weaker the descriptor, the more whole-drive alignment matters
\item At night in falling snow even MegaLoc needs alignment: 87--93\% to 99\% of frames
\end{highlights}
\end{frontmatter}
\section{Introduction}\label{sec:intro}

Buses, refuse trucks and survey vehicles drive the same streets again and again. Once its satellite and inertial data are post-processed, every such drive carries accurate positions and can be kept, as multi-season datasets that loop one route for a year show \cite{ref23}. A later drive of the same route can then be localised visually by finding, for each of its frames, the frame of a stored drive taken at the same place. This matters wherever satellite positioning is degraded or the images themselves must be placed on the route, as when vehicle cameras are used to survey road assets \cite{ref17,ref18,ref19}.

Visual place recognition matches each image on its own to the most similar stored image \cite{ref33}. Descriptors have improved rapidly, from hand-crafted features \cite{ref24} through NetVLAD \cite{ref01} and MixVPR \cite{ref02} to descriptors built on foundation models, such as AnyLoc \cite{ref03} and MegaLoc \cite{ref34}, which match images across day and night, seasons and viewpoints. Sequence methods instead use the order of the frames: SeqSLAM searches for straight paths through a matrix of image differences \cite{ref04}, and flow, graph and path formulations find the best ordered alignment \cite{ref07,ref08,ref09,ref10}. Most sequence methods were proposed and evaluated with the descriptors of their time. Whether they are still worth their cost with current descriptors, and under which conditions, has rarely been measured under one protocol.

We study this question for drives that cover the same route from start to end, matched after the drive. Our earlier work posed the alignment of a new drive with a stored one as a minimum cut in a three-dimensional graph \cite{ref11} (Fig.~\ref{fig:graph}). Here we revise that formulation: a larger smoothness weight and a coarse-to-fine centring that keeps the search band on the true alignment. \rev{We also show that the cut minimises an energy over a chain, so dynamic programming minimises the same energy exactly. We use it to solve each resolution over the whole drive at once, where the max-flow solver of our earlier version needed overlapping windows (Section~\ref{sec:method}).} The alignment pays little where images agree and pays for every jump in alignment, so the order of the frames carries the match through stretches where single images say little.

We then compare seven matchers under one protocol: single-frame matching with and without a route prior, SeqSLAM with and without it, a tuned exact forward-only path search, the 2018 cut and ours, each with four descriptors from HOG to MegaLoc (Section~\ref{sec:results}). The answer depends on the descriptor. With HOG and ResNet-101, alignment does most of the work, and ours is best at night. With MixVPR, alignment is needed at night only. With MegaLoc, single images suffice on the first route, but not at night in falling snow, where alignment recovers almost every frame (Section~\ref{sec:res-snow}). \rev{Solving whole drives rather than windows matters most where images say least, because the windows break the coarse alignment at their seams (Section~\ref{sec:res-window}).}

Our contributions are:
\begin{enumerate}
\tightlist
\item \rev{A revised whole-drive alignment: the minimum-cut energy of our earlier work, shown to be a chain and minimised exactly by dynamic programming at a coarse and a fine resolution, which aligns a drive of 4{,}000--5{,}500 frames in seconds on a CPU (Section~\ref{sec:method}).}
\item A controlled comparison of seven matchers and four descriptors over a year of drives of one route, under night, rain, snow and seasonal change, against three reference drives, with paired segment-bootstrap intervals, \rev{and a measurement of what solving whole drives instead of windows changes, and why} (Sections~\ref{sec:res-main}--\ref{sec:res-stats}).
\item A stress test at night in falling snow, selected by screening further drives with the strongest descriptor, showing that alignment still matters for foundation-model descriptors (Section~\ref{sec:res-snow}).
\item An open evaluation protocol: drive lists, frame selection and settings, released with the code.
\end{enumerate}

\section{Related work}\label{sec:related}

\textbf{Single-image place recognition.} Global descriptors retrieve the most similar stored image \cite{ref33}. Learned aggregation such as NetVLAD \cite{ref01} and MixVPR \cite{ref02} made retrieval robust to moderate change; descriptors built on foundation models, AnyLoc \cite{ref03} and MegaLoc \cite{ref34}, extend this to strong changes in lighting, season and viewpoint. They remain single-image methods: they give no notion of where neighbouring frames should match, and their errors at night are scattered over the route. We use them, and older HOG \cite{ref24} and ResNet-101 \cite{ref25} features, as inputs: any descriptor that gives a cost between two images can drive the alignment.

\textbf{Sequence matching.} SeqSLAM searches for straight-line paths through the difference matrix over a range of constant relative speeds \cite{ref04}. Learned sequential descriptors such as SeqNet summarise short sequences into one vector \cite{ref05,ref06}, and multi-view spatio-temporal sequence descriptors extend this to the diverse and unstructured driving environments of Indian roads \cite{refAH,ref20}. Both assume roughly constant relative speed within a window. Learned estimates of when sequence matching can be trusted \cite{ref12} and fusion of descriptors across traversals \cite{ref13} address different questions from ours.

\textbf{Flow, graph and path formulations.} Naseer et al.\ cast matching as a minimum-cost flow in a data-association graph with hidden nodes that absorb occlusions and new places \cite{ref07,ref08}. Vysotska and Stachniss search such a graph online and lazily, and extend it to several reference sequences \cite{ref09}. Schubert et al.\ pose sequence matching as a factor graph solved by non-linear least squares \cite{ref10}. These methods find the cheapest ordered path, which forbids or penalises steps backwards. Our earlier work posed the alignment instead as a minimum cut in Ishikawa's graph for labels with convex pairwise costs \cite{ref21,ref11}: every frame's shift from a centre path is a label, and the cut is the exact minimiser of matching cost plus a penalty on every change of shift. Here we revise its smoothness weight, add coarse-to-fine centring and minimise the same energy exactly over whole drives by dynamic programming.

\section{Whole-drive alignment}\label{sec:method}

\begin{figure*}[t]
\centering
\includegraphics[width=\textwidth]{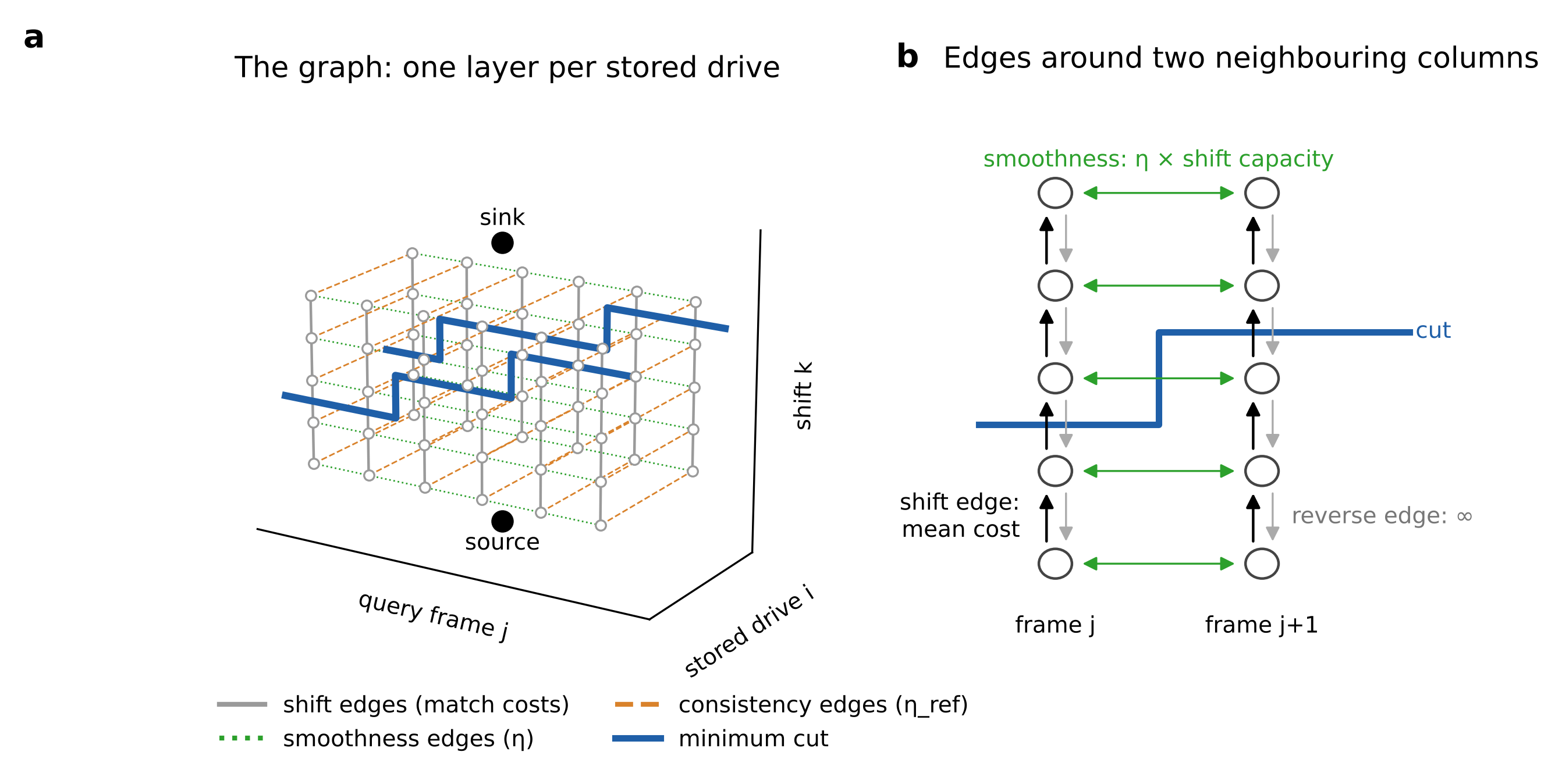}
\caption{The alignment graph. (a) One layer of nodes (j, k) per stored drive i; a node matches query frame j to the frame k steps from that drive's centre path. The minimum cut between source and sink crosses every column once and so picks one shift per query frame. (b) Two neighbouring columns: shift edges carry the mean matching cost of their two nodes, reverse edges are infinite so a column is cut only once, and smoothness edges carry η times the shift capacity, so a cut that changes shift between frames pays for every shift it crosses.}
\label{fig:graph}
\end{figure*}

A stored drive \(R_i\) of the route is a sequence of frames with descriptors \(r_{i,1}, \ldots, r_{i,M}\) and known positions. A new drive \(Q\) has frames with descriptors \(q_1, \ldots, q_N\) and no reliable positions. Alignment assigns every query frame \(j\) a reference frame \(m_i(j)\); the position of that frame is the position of \(j\). Instead of matching frame by frame, we align the whole drive at once by minimising one energy, which our earlier work solved as a minimum cut (Fig.~\ref{fig:graph}), so that the order of the frames carries each match through stretches where single images say little. The formulation revises our earlier max-flow alignment of visual experiences \cite{ref11}.

\subsection{Costs}

For descriptors \(q_{j}\) and \(r_{i,m}\), the cost of matching query frame j to frame m of reference i is

\begin{equation}
c_i(j, m) = 1 - \frac{q_j^\top r_{i,m}}{\lVert q_j \rVert \, \lVert r_{i,m} \rVert}
\end{equation}

clipped to {[}0, 1{]}. Reference frames outside the sequence get cost 1.

\subsection{Graph}\label{sec:graph}

Each reference i has a centre path \(m_{i}\)(j), the frame around which query frame j is searched (Section~\ref{sec:c2f}). Node (i, j, k) stands for matching query frame j to frame \(m_{i}\)(j) + k of reference i, with k in {[}−K, K{]}. The construction follows Ishikawa's graph for labels with convex pairwise costs \cite{ref21}, with the shift as the label.

\begin{itemize}
\tightlist
\item
  \textbf{Shift edges} run from (i, j, k) to (i, j, k+1), with capacity equal to the mean cost of the two nodes. Cutting the edge between k and k+1 selects that match. Reverse shift edges are infinite, so each column (i, j) is cut exactly once.
\item
  \textbf{Smoothness edges} link (i, j, k) and (i, j+1, k) in both directions, with capacity η times the local shift capacity. A cut that jumps between neighbouring query frames pays for every shift it crosses.
\item
  The source connects to every k = −K node, and every k = +K node connects to the sink, with infinite capacity.
\end{itemize}

The minimum cut can be found exactly with any max-flow solver; our earlier version used Dinic's algorithm \cite{ref22}. In each column, the cut edge's endpoint with the lower cost gives the match. The cost of the chosen match can serve as a per-frame confidence score. The original formulation also coupled several stored drives inside one graph \cite{ref11}; in our tests this made no measurable difference, so each stored drive is aligned separately.

\rev{\textbf{Exactness and dynamic programming.} Every column is cut exactly once, and smoothness edges link only neighbouring columns. Writing \(a_j\) for the shift edge cut in column \(j\), the cut therefore minimises an energy over a chain,
\begin{equation}
E(a) = \sum_{j} U_j(a_j) + \sum_{j} V_j(a_j, a_{j+1}),
\label{eq:energy}
\end{equation}
\begin{equation}
V_j(a, b) = \sum_{\min(a,b) < k \le \max(a,b)} w_j(k),
\label{eq:pairwise}
\end{equation}
where \(U_j(a)\) is the capacity of the shift edge and \(w_j(k)\) that of the smoothness edges at shift \(k\). A chain energy is minimised exactly by dynamic programming in \(O(N L^{2})\) time for \(L = 2K\) labels, so the two solvers return the same alignment. On random instances built as above they agree to rounding error, and on three windows of the night drive they return the same energy and the same labels. We therefore minimise Eq.~\eqref{eq:energy} by dynamic programming. The solver explains none of the differences between our alignment and the exact path search of Section~\ref{sec:setup}, which is also solved by dynamic programming. The two minimise different energies: ours lets the matched reference frame move backwards at a price and weights the price of each jump by the matching costs it crosses, whereas the path search forbids backward steps and adds no smoothness term.}

\subsection{Coarse-to-fine centring}\label{sec:c2f}

\begin{figure*}[t]
\centering
\includegraphics[width=\textwidth]{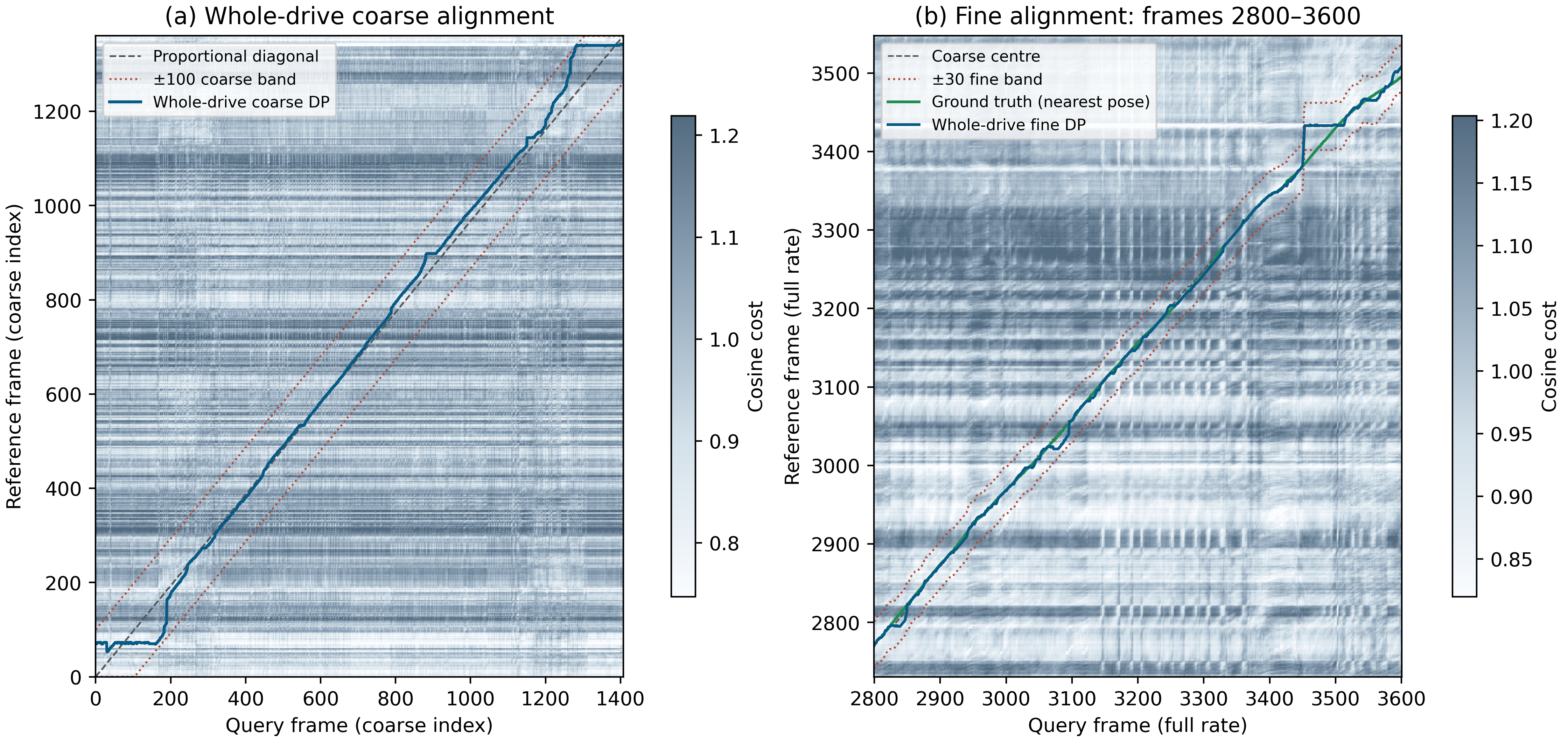}
\caption{Coarse-to-fine centring on the night drive against the sunny April reference (HOG); the background is the cosine matching cost, darker = less similar (colour range: each panel's 1st to 99th percentile). (a) The whole-drive coarse alignment on every third frame, searched within $\pm$100 coarse frames ($\pm$300 full-rate frames) of the proportional diagonal. (b) Query frames 2{,}800--3{,}600 at full rate: the whole-drive fine alignment, searched $\pm$30 frames around the coarse alignment, against the ground truth (nearest reference pose).}
\label{fig:c2f}
\end{figure*}

The band ±K must contain the true match. A fixed diagonal fails when drives differ in speed or stop pattern, and centring on single-frame best matches fails when single images are unreliable, as at night. We first minimise the same energy on every f-th frame of both sequences (f = 3), centred on the proportional diagonal with a wide band of ±300 full-rate frames (±100 coarse frames). Its matches are interpolated to full rate and median-filtered, and the fine stage is centred on them (Fig.~\ref{fig:c2f}). This assumes that query and reference cover the same route from start to end, as for vehicles on fixed routes; Section~\ref{sec:discussion} discusses drives that do not. \rev{Both stages are solved over the whole drive at once. Exactness therefore holds within each stage's search band: the coarse optimum within $\pm$100 coarse frames of the proportional diagonal, and the fine optimum within $\pm$K frames of the smoothed coarse alignment, not over every possible alignment. Our earlier version solved each stage in overlapping windows of 300 frames (overlap 50), each exactly, stitched by distance to the window edge; we keep it as a comparison (Section~\ref{sec:res-window}).}

\textbf{Complexity.} \rev{With \(L = 2K\) labels, dynamic programming over a drive of \(N\) frames takes \(O(N L^{2})\) time and \(O(N L)\) memory for the back-pointers; the coarse pass on every third frame, with its wider band, costs somewhat more than the fine pass. The cost matrix within the bands dominates the total.} Runtime is reported in Section~\ref{sec:res-runtime}.

\section{Experimental setup}\label{sec:setup}

\textbf{Boreas, Glen Shields route.} Loops of one route in Toronto \cite{ref23}. Queries: night (2021-09-14), rain (2021-04-29), falling snow (2021-01-26) and a cloudy drive six months after the first reference (2021-10-15). References: three sunny drives (2021-04-08, 2021-06-17, 2021-09-02); every query is matched against each in turn, giving twelve query--reference pairs per descriptor and method. Frames are taken at 5\,Hz, frames with speed below 1\,m/s are dropped, and the bottom 500 pixel rows are cropped to remove the bonnet, leaving 4{,}081 to 5{,}511 frames per drive. Ground truth comes from post-processed Applanix GNSS--INS poses; every query frame has a reference frame within 25\,m. This is our own protocol, not the official Boreas localisation split.

\textbf{Night in falling snow.} The Glen Shields drives include one night drive and none with falling snow at night. To find conditions that defeat the strongest descriptor, we screened further drives with MegaLoc single-frame matching: two later Glen Shields drives against the April 2021 reference, and four drives of the Boreas Industrial route recorded on the evening of 2024-12-23, all in falling snow, against a sunny drive of that route with snow on the ground (2024-12-05). A full evaluation was triggered for drives whose MegaLoc single-frame accuracy fell below 0.90, a threshold fixed before screening; one drive qualified (17:18). We added the other night drive of that evening (17:01, 0.934) afterwards, so that the stress test does not rest on one drive chosen for being the worst (Section~\ref{sec:res-snow}).

\textbf{Descriptors.} HOG \cite{ref24} at 960\,\(\times\)\,540 with 30-pixel cells, reduced to 1024 dimensions by PCA fitted on the reference only; ResNet-101 \cite{ref25} pooled ImageNet features (2048-D); MixVPR \cite{ref02} with the official ResNet-50 GSV-Cities checkpoint (4096-D); and MegaLoc \cite{ref34} with the official weights at 322\,\(\times\)\,322 input (8448-D). No model is trained or fine-tuned.

\textbf{Matchers.} Single-frame best match by cosine similarity; SeqSLAM \cite{ref04} with straight-line search over 20 relative speeds from 0.5 to 2.0 and a 10-frame window, contrast enhancement off; both also with a route prior that restricts the search to the proportional diagonal \(\pm\)300 frames, the same band as our coarse pass. An exact forward-only path search after Naseer et al.\ \cite{ref08} and Vysotska and Stachniss \cite{ref09}: dynamic programming over the same band, with steps of 0 to \(F\) reference frames and optional hidden states of cost \(h\). \(F\) and \(h\) were tuned on the same sunny pair as our coarse factor, over \(F \in \{2, 3, 5, 8\}\) and \(h \in \{0.3, \ldots, 1.0, \infty\}\); the best setting is \(F = 2\) with no hidden states. A narrower first grid (\(h \le 0.7\)) left the baseline rejecting almost all night frames, which would have overstated our advantage. The 2018 cut \cite{ref11} uses \(\eta = 0.01\) with centring at factor 5; without centring it fails on long drives (Appendix~\ref{app:ablation}).

\textbf{Settings.} \(\eta = 0.1\) and \(K = 30\) were set on one synthetic route before any real data was used. The coarse factor \(f = 3\) was chosen from \(\{2, 3, 5\}\) on a pair of sunny drives (2021-06-17 against 2021-04-08) that is not used as a query; the coarse band is \(\pm\)100 coarse frames. \rev{Both stages are solved over the whole drive; the earlier version's windows had 300 frames with an overlap of 50.} No setting is tuned on the evaluation queries or on the Industrial drives.

\textbf{Metrics.} Accuracy is the share of query frames whose match lies within 25\,m of the true position (10\,m values are in the released tables). For the Glen Shields drives we report the mean over the three references. Intervals come from resampling consecutive 500\,m route segments, for one method (1{,}000 draws) or for the paired difference between two methods (5{,}000 draws), with the April reference.

\section{Results}\label{sec:results}

\subsection{Seven matchers, four descriptors}\label{sec:res-main}

The weaker the descriptor, the more alignment matters (Table~\ref{tab:main}). With HOG and ResNet-101, single frames place 42\% and 26\% of frames within 25\,m over the four conditions; the exact path search reaches 80\% and 70\%, and our whole-drive alignment 89\% and 82\%. SeqSLAM, even with the route prior, stays far behind both exact alignments. With MixVPR every exact alignment is close to perfect by day, but single frames place only 39\% of night frames, SeqSLAM with the prior 68\%, the path search 98.2\% and ours 99.3\%. With MegaLoc single frames already place 98\% of frames, and 93\% at night; every sequence method lifts this above 99\%. Our alignment is ahead of the 2018 formulation by 9 to 24 points with HOG and ResNet-101, over all conditions and at night. \rev{Solving each stage over the whole drive instead of in windows adds 3.7 and 5.9 points over all conditions and 13.0 and 14.6 points at night (Section~\ref{sec:res-window}).}

\begin{table*}[!t]
\centering
\small
\caption{Share of query frames matched within 25\,m on Boreas Glen Shields: mean over the four query conditions (All) and the night query alone (Night), each averaged over three sunny reference drives. \rev{``Ours, windowed'' is the earlier version, solved in overlapping windows; ``Ours, whole drive'' is the proposed configuration.} Best per column in bold; ties at three decimals are all marked.}
\label{tab:main}
\setlength{\tabcolsep}{3pt}
\begin{tabularx}{\textwidth}{>{\raggedright\arraybackslash}p{0.25\textwidth}YYYYYYYY}
\toprule
Method & \multicolumn{2}{c}{HOG} & \multicolumn{2}{c}{ResNet-101} & \multicolumn{2}{c}{MixVPR} & \multicolumn{2}{c}{MegaLoc} \\
\cmidrule(lr){2-3} \cmidrule(lr){4-5} \cmidrule(lr){6-7} \cmidrule(lr){8-9}
 & All & Night & All & Night & All & Night & All & Night \\
\midrule
Single frame & 0.421 & 0.042 & 0.260 & 0.055 & 0.844 & 0.386 & 0.982 & 0.934 \\
Single frame + route prior & 0.609 & 0.188 & 0.397 & 0.129 & 0.892 & 0.575 & 0.990 & 0.962 \\
SeqSLAM & 0.470 & 0.042 & 0.307 & 0.059 & 0.870 & 0.491 & 0.995 & 0.986 \\
SeqSLAM + route prior & 0.666 & 0.223 & 0.443 & 0.143 & 0.920 & 0.682 & 0.997 & 0.991 \\
Exact path search & 0.795 & 0.260 & 0.697 & 0.234 & 0.994 & 0.982 & 0.998 & 0.998 \\
Min-cut, 2018 formulation & 0.795 & 0.434 & 0.658 & 0.283 & 0.987 & 0.948 & 0.999 & 0.998 \\
Ours, windowed (earlier version) & 0.851 & 0.541 & 0.763 & 0.328 & \textbf{0.998} & \textbf{0.993} & \textbf{1.000} & \textbf{1.000} \\
Ours, whole drive & \textbf{0.888} & \textbf{0.671} & \textbf{0.822} & \textbf{0.474} & \textbf{0.998} & \textbf{0.993} & \textbf{1.000} & \textbf{1.000} \\
\bottomrule
\end{tabularx}
\end{table*}

\subsection{Where alignment helps}\label{sec:res-cond}

Alignment's advantage over the path search is concentrated where images say least (Table~\ref{tab:cond}). At night our alignment more than doubles HOG's accuracy (26\% to 67\%) and doubles ResNet-101's (23\% to 47\%); in snow it adds 25 points for ResNet-101. In rain and seasonal change the path search is as good or better: by 3.6 points for HOG in rain and 3.2 points for ResNet-101 in seasonal change. With MixVPR and MegaLoc the two exact alignments differ by about one point at most.

\begin{table*}[!t]
\centering
\footnotesize
\caption{Accuracy within 25\,m by query condition for the exact path search (Path), our earlier windowed version (Wind.) and our whole-drive alignment (Whole), mean over three sunny references.}
\label{tab:cond}
\setlength{\tabcolsep}{2.5pt}
\begin{tabularx}{\textwidth}{>{\raggedright\arraybackslash}p{0.1\textwidth}YYYYYYYYYYYY}
\toprule
Query & \multicolumn{3}{c}{HOG} & \multicolumn{3}{c}{ResNet-101} & \multicolumn{3}{c}{MixVPR} & \multicolumn{3}{c}{MegaLoc} \\
\cmidrule(lr){2-4} \cmidrule(lr){5-7} \cmidrule(lr){8-10} \cmidrule(lr){11-13}
 & Path & Wind. & Whole & Path & Wind. & Whole & Path & Wind. & Whole & Path & Wind. & Whole \\
\midrule
Night & 0.260 & 0.541 & 0.671 & 0.234 & 0.328 & 0.474 & 0.982 & 0.993 & 0.993 & 0.998 & 1.000 & 1.000 \\
Snow & 0.988 & 0.990 & 0.990 & 0.639 & 0.795 & 0.890 & 0.999 & 1.000 & 1.000 & 0.998 & 1.000 & 1.000 \\
Rain & 0.946 & 0.891 & 0.910 & 0.926 & 0.978 & 0.968 & 0.998 & 1.000 & 1.000 & 0.997 & 1.000 & 1.000 \\
Seasonal & 0.985 & 0.980 & 0.980 & 0.990 & 0.950 & 0.958 & 0.999 & 1.000 & 1.000 & 0.999 & 1.000 & 1.000 \\
\bottomrule
\end{tabularx}
\end{table*}

\begin{figure*}[t]
\centering
\includegraphics[width=\textwidth]{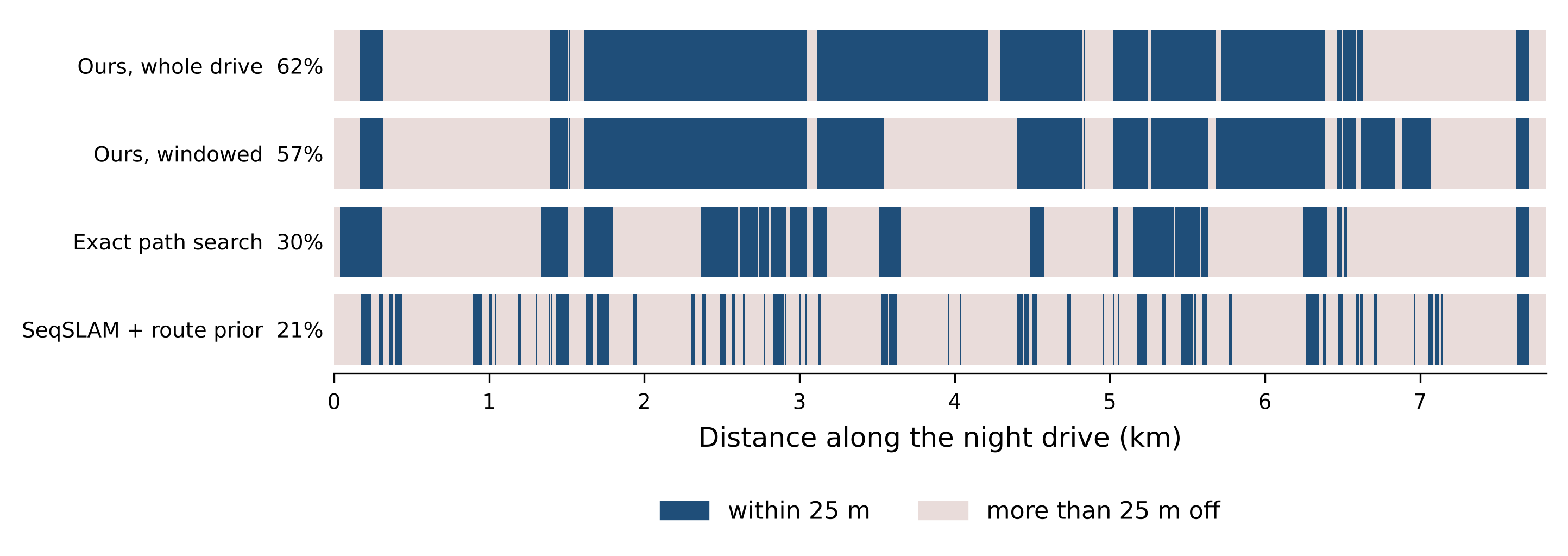}
\caption{The night drive against the sunny April reference, HOG descriptors: stretches of the 7.7\,km drive where each method's match lies within 25\,m of the true position (dark) or not (light). Percentages are the share of frames within 25\,m for this reference; Table~\ref{tab:main} averages three references.}
\label{fig:night}
\end{figure*}

\begin{figure*}[t]
\centering
\includegraphics[width=\textwidth]{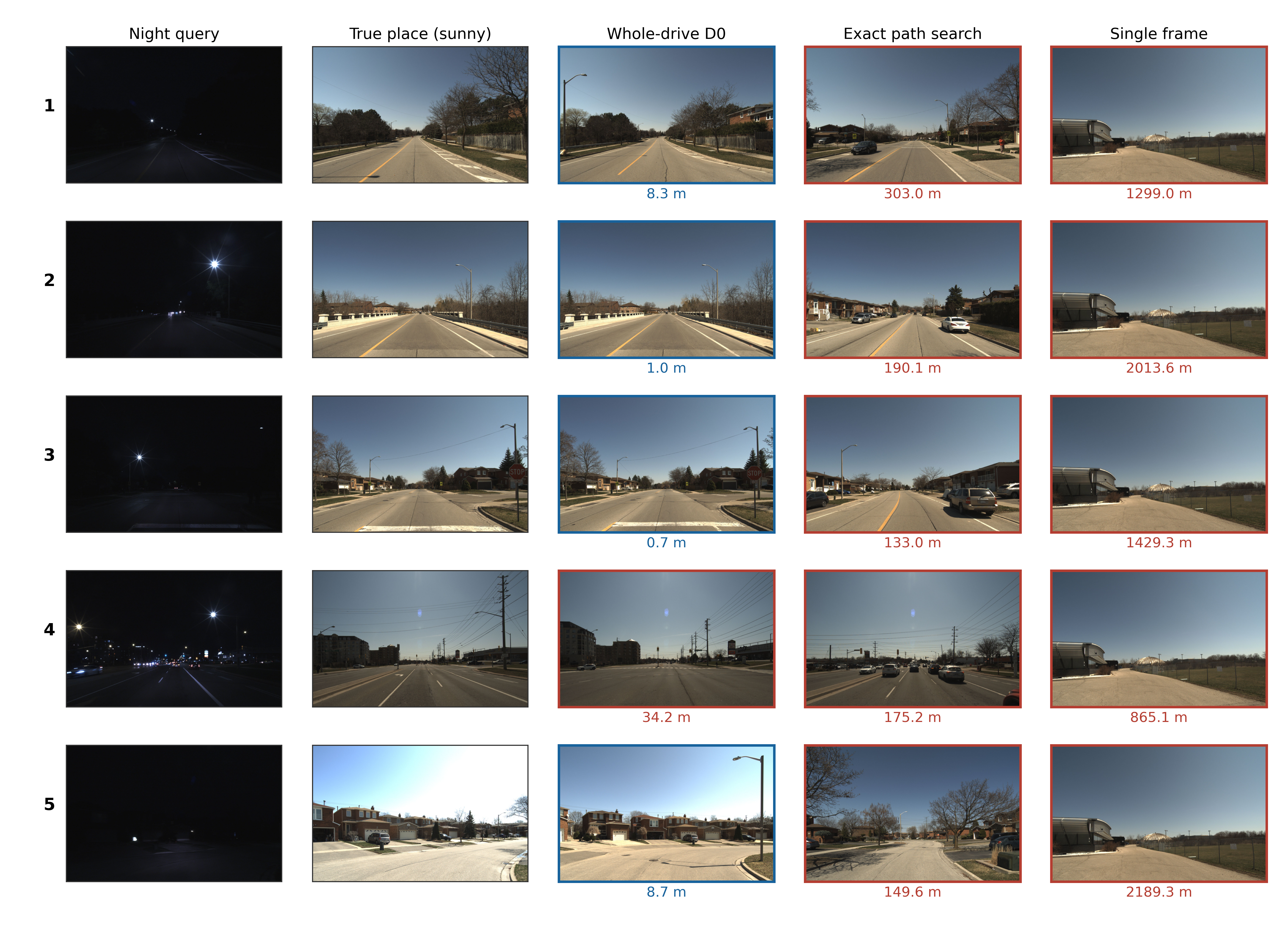}
\caption{Five night frames (HOG) and the sunny reference frames chosen for them by our whole-drive alignment (D0), the exact path search and single-frame matching. Under each match is its position error, blue within 25\,m, red otherwise. In rows 1--3 and 5 our alignment finds the right place while the path search and single-frame matching do not; in row 4 it misses by 34\,m, where the earlier windowed version was within 15\,m, and in row 5 it is within 9\,m, where the windowed version missed by 322\,m. Single-frame matching sends all five night frames to the same short stretch of a sunny drive (an access road beside a field). The rows illustrate typical cases and are not a performance estimate. Camera frames from Boreas \cite{ref23}, CC BY 4.0.}
\label{fig:qualitative}
\end{figure*}

\textbf{Why.} Under weak descriptors, the cheapest path is often not the right one. Both alignments find the exact minimum of their own energy within their own search band, so the difference lies in the energies and the bands (Section~\ref{sec:graph}). The path search follows the lowest-cost route through the cost matrix and, at night, is drawn onto stretches where many night frames look alike. Ours first aligns the whole drive at a coarse resolution and then searches only $\pm$30 frames around that alignment, so where the coarse alignment is right the fine stage cannot be drawn far away (Fig.~\ref{fig:night}). Matched image by image, the night frames collapse onto one short stretch of the sunny drive; aligned as a whole, the same frames find their places, except where the night image shows almost nothing (Fig.~\ref{fig:qualitative}). Our alignment has its own failure, seen in rain with HOG, where it jumps ahead and stalls until the query catches up while the path search stays on the true alignment (Appendix~\ref{app:ablation}).

\rev{\subsection{Whole drive versus windows}\label{sec:res-window}

Solving each stage over the whole drive never raised the energy. In all 162 same-stage, same-domain comparisons over the 54 query--reference--descriptor pairs, the whole-drive energy was lower in 75 and equal in 87, by at most 2.3\% at the coarse stage and 0.3\% at the fine stage. Its effect on accuracy is concentrated where images say least. Over the Glen Shields drives it adds 3.7 points for HOG (95\% interval +1.1 to +6.7) and 5.9 points for ResNet-101 (+3.6 to +8.6), and at night 13.0 points (+3.0 to +24.4) and 14.6 points (+6.9 to +22.5). On the two Industrial night drives in falling snow it raises HOG from 6.2\% to 30.7\% and from 9.8\% to 29.1\% (+9.6 to +43.9 and +3.9 to +41.2). These intervals resample 500\,m route segments (5{,}000 draws, the same draw for the three references of a query). They are follow-up analyses of a configuration adopted after a first comparison of the two, not prospective tests.

The reason is visible in the coarse alignment (Fig.~\ref{fig:handover}). Within each window the windowed coarse solution drifts away from the truth and snaps back where the next window takes over. All 21 jumps of more than 100 reference frames between neighbouring query frames in the windowed coarse alignments fall at window hand-overs, and the whole-drive alignments have none. While the coarse alignment is more than 30 frames off, the fine search band cannot contain the true match. The windowed coarse alignment is that far off on 35--46\% of the night frames against the three references and on 86\% of the Industrial 17:18 frames; the whole-drive alignment on 18--30\% and 66\%. The whole-drive alignment is not right everywhere, and still leaves the band near the start and end of the night drive, but the breaks at the seams disappear.

\begin{figure*}[t]
\centering
\includegraphics[width=\textwidth]{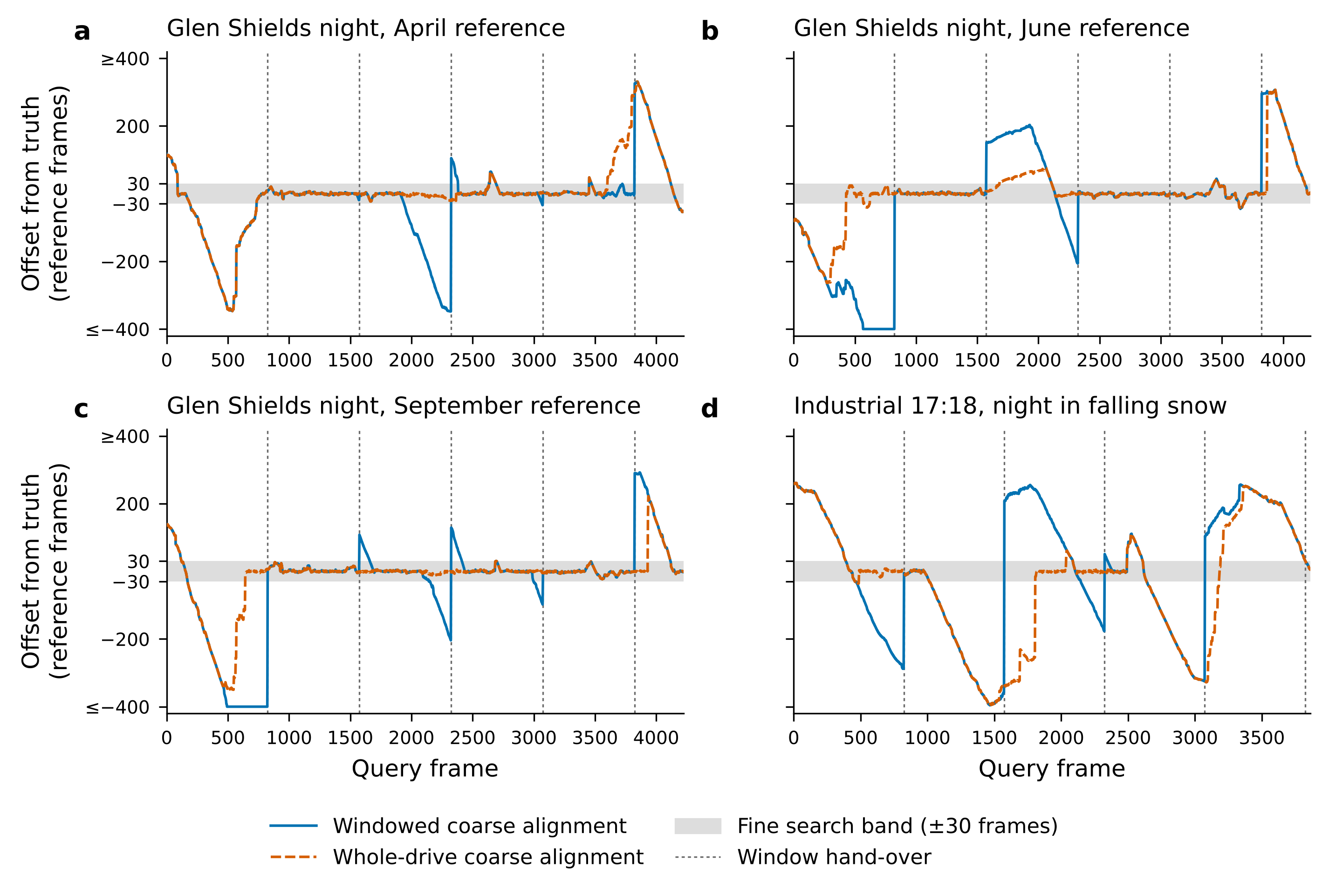}
\caption{Why whole drives beat windows, HOG. Offset of the coarse alignment from the true reference frame along the query drive, for the windowed coarse stage (solid) and the whole-drive coarse stage (dashed), on the night drive against the three sunny references (a--c) and on the Industrial night drive in falling snow (d). Offsets beyond $\pm$400 frames are drawn at the edge. Grey: the $\pm$30-frame band that the fine stage searches; dotted lines: window hand-overs. True reference frames come from a monotone projection of the query's ground-truth positions onto the reference drive.}
\label{fig:handover}
\end{figure*}

\textbf{What carries the gain.} Holding the solver fixed and changing one ingredient at a time shows that the coarse stage does almost all of the work (Table~\ref{tab:abl}). Replacing only the fine stage by a whole-drive solution changes accuracy by at most 0.3 points; replacing the coarse stage recovers the gain. The fine stage and its cost-weighted smoothness add little: dropping the weighting (D2), or the fine stage altogether (D4, the coarse alignment interpolated to full rate), changes accuracy by at most 2.6 points and often raises it slightly. Forbidding backward moves (D1) leaves no feasible alignment within the $\pm$30 band for HOG at night, and the path search restricted to our band (P1) is infeasible on six of the 22 pairs, all shown in Table~\ref{tab:abl}: within a narrow band, the freedom to move backwards keeps a solution feasible. \rev{Over all 54 pairs the fine stage adds nothing measurable: the full configuration (D0) is better than coarse alignment alone (D4) on 9 pairs, equal on 24 and worse on 21. Over the Glen Shields pairs the paired difference D0 $-$ D4 is +0.1 points for HOG ($-$0.1 to +0.4) and $-$0.3 points for ResNet-101 ($-$0.7 to $-$0.05), and on the Industrial drives $-$1.2 points for HOG ($-$3.7 to +0.2).} The configuration (D0) was fixed before these comparisons, and we report D4 as a finding rather than adopt it.

\begin{table*}[!t]
\centering
\footnotesize
\caption{What carries the gain: accuracy within 25\,m when one ingredient of our alignment is changed, all solved exactly. Glen Shields columns use the April reference; Industrial columns the 2024-12-05 reference. ``inf.'': no alignment satisfies the constraints within the band. D1 forbids the matched reference frame to move backwards; D2 replaces the cost-weighted smoothness by $\eta$ times the mean shift capacity of the pair; D4 interpolates the coarse alignment to full rate with no fine stage; P1 runs the exact path search in D0's $\pm$30-frame band.}
\label{tab:abl}
\setlength{\tabcolsep}{2.5pt}
\begin{tabularx}{\textwidth}{>{\raggedright\arraybackslash}p{0.27\textwidth}YYYYYYYY}
\toprule
 & \multicolumn{5}{c}{Glen Shields} & \multicolumn{3}{c}{Industrial} \\
\cmidrule(lr){2-6} \cmidrule(lr){7-9}
Variant & HOG night & ResNet night & HOG rain & ResNet snow & ResNet seas. & HOG 17:01 & HOG 17:18 & MixVPR 17:18 \\
\midrule
Ours, whole drive (D0) & 0.624 & 0.375 & 0.906 & 0.922 & 0.934 & 0.307 & 0.291 & 0.847 \\
D0, forward only (D1) & inf. & 0.371 & 0.906 & 0.923 & 0.938 & 0.301 & 0.294 & 0.846 \\
D0, unweighted smoothness (D2) & 0.624 & 0.376 & 0.906 & 0.933 & 0.937 & 0.307 & 0.316 & 0.847 \\
Forward only and unweighted (D3) & inf. & 0.372 & 0.906 & 0.934 & 0.938 & 0.301 & 0.296 & 0.846 \\
Coarse alignment only (D4) & 0.633 & 0.379 & 0.906 & 0.934 & 0.939 & 0.305 & 0.317 & 0.849 \\
Windowed coarse, whole-drive fine & 0.569 & 0.280 & 0.858 & 0.922 & 0.929 & 0.062 & 0.098 & 0.871 \\
Windowed coarse and fine (earlier version) & 0.569 & 0.277 & 0.858 & 0.922 & 0.929 & 0.062 & 0.098 & 0.871 \\
Exact path search (P0) & 0.303 & 0.205 & 0.996 & 0.803 & 0.989 & 0.077 & 0.064 & 0.829 \\
Path search in D0's band (P1) & inf. & inf. & inf. & 0.871 & inf. & inf. & inf. & 0.830 \\
\bottomrule
\end{tabularx}
\end{table*}

\textbf{What the whole drive loses.} With MixVPR on the Industrial night drives the whole-drive alignment places 1.7 and 2.5 points fewer frames than the windowed version (intervals $-$4.8 to 0.0 and $-$5.4 to 0.0). Compared frame by frame, 63 and 154 frames that the windowed version placed correctly are lost, against 0 and 59 gained. With ResNet-101 in rain it loses 1.1 points on average and 3.4 points against the June reference. A lower energy does not guarantee a better alignment for every descriptor.}

\rev{\subsection{Recovery and preservation}\label{sec:res-rec}

Measured against single-frame matching, our alignment recovers 67\% of HOG's and 46\% of ResNet-101's failed night frames, against 25\% and 21\% for the path search (Table~\ref{tab:rec}). At night it also keeps more of the frames that single matching already got right (65\% and 77\%, against 44\% and 64\%); neither alignment keeps all of them. On the Industrial 17:18 drive it recovers 92\% of MegaLoc's failures while losing 6 correct frames, a 91\% reduction in failures; the path search recovers 91\% but loses 28, an 85\% reduction. In rain with HOG the path search recovers more, 92\% against 87\%.

\begin{table*}[!t]
\centering
\footnotesize
\caption{Recovery and preservation against single-frame matching. Rec.: share of frames that single-frame matching places more than 25\,m off and the alignment places within 25\,m. Pres.: share of frames that single-frame matching places within 25\,m and the alignment keeps within 25\,m. Glen Shields: counts summed over three references; Industrial: night drives in falling snow, no ResNet-101 descriptors. ``--'': no single-frame failures to recover.}
\label{tab:rec}
\setlength{\tabcolsep}{2.5pt}
\begin{tabularx}{\textwidth}{>{\raggedright\arraybackslash}p{0.1\textwidth}>{\raggedright\arraybackslash}p{0.13\textwidth}YYYYYYYY}
\toprule
 & & \multicolumn{2}{c}{HOG} & \multicolumn{2}{c}{ResNet-101} & \multicolumn{2}{c}{MixVPR} & \multicolumn{2}{c}{MegaLoc} \\
\cmidrule(lr){3-4} \cmidrule(lr){5-6} \cmidrule(lr){7-8} \cmidrule(lr){9-10}
Query & Method & Rec. & Pres. & Rec. & Pres. & Rec. & Pres. & Rec. & Pres. \\
\midrule
Night & Path & 0.252 & 0.438 & 0.211 & 0.635 & 0.974 & 0.993 & 0.999 & 0.998 \\
 & Whole drive & 0.672 & 0.647 & 0.457 & 0.769 & 0.993 & 0.993 & 1.000 & 1.000 \\
Snow & Path & 0.962 & 0.999 & 0.591 & 0.905 & 0.954 & 1.000 & 0.781 & 1.000 \\
 & Whole drive & 0.965 & 1.000 & 0.877 & 0.961 & 1.000 & 1.000 & 1.000 & 1.000 \\
Rain & Path & 0.922 & 0.985 & 0.891 & 0.992 & 1.000 & 0.998 & -- & 0.997 \\
 & Whole drive & 0.867 & 0.982 & 0.952 & 0.998 & 1.000 & 1.000 & -- & 1.000 \\
Seasonal & Path & 0.971 & 0.996 & 0.989 & 0.991 & 1.000 & 0.999 & -- & 0.999 \\
 & Whole drive & 0.958 & 0.999 & 0.928 & 0.989 & 1.000 & 1.000 & -- & 1.000 \\
\midrule
Ind. 17:01 & Path & 0.054 & 0.444 & -- & -- & 0.926 & 0.996 & 0.937 & 0.998 \\
 & Whole drive & 0.296 & 0.472 & -- & -- & 0.874 & 0.989 & 0.975 & 0.999 \\
Ind. 17:18 & Path & 0.039 & 0.505 & -- & -- & 0.785 & 0.994 & 0.907 & 0.992 \\
 & Whole drive & 0.267 & 0.708 & -- & -- & 0.812 & 0.973 & 0.922 & 0.998 \\
\bottomrule
\end{tabularx}
\end{table*}}

\subsection{How certain the differences are}\label{sec:res-stats}

Resampling route segments confirms the pattern (Table~\ref{tab:pair}; per-method values in Table~\ref{tab:s1}). With the April reference, our alignment is ahead of the path search at night with HOG (+32.1 points, interval +15.5 to +48.8), ResNet-101 (+17.1, +1.4 to +34.0) and MixVPR (+1.6, +0.5 to +2.8), and in snow with ResNet-101 (+12.0, +2.6 to +24.4). The path search is ahead in rain with HOG ($-$9.0, $-$22.0 to $-$0.5). For ResNet-101 in seasonal change the interval just reaches zero ($-$5.5, $-$13.0 to 0.0). With MegaLoc every difference is below one point. \rev{With 250\,m or 1{,}000\,m segments instead of 500\,m (Table~\ref{tab:blk}), the classification of 13 of the 16 comparisons is unchanged: the ResNet-101 night gain includes zero with 1{,}000\,m segments, and the ResNet-101 differences in rain and seasonal change move just across zero.}

\begin{table*}[!t]
\centering
\footnotesize
\caption{Paired difference in accuracy within 25\,m, our whole-drive alignment minus the exact path search (Diff.), April reference, with 95\% intervals from resampling 500\,m route segments for both methods at once (5{,}000 draws). Positive favours our alignment.}
\label{tab:pair}
\setlength{\tabcolsep}{3pt}
\begin{tabularx}{\textwidth}{>{\raggedright\arraybackslash}p{0.1\textwidth}YYYYYYYY}
\toprule
Query & \multicolumn{2}{c}{HOG} & \multicolumn{2}{c}{ResNet-101} & \multicolumn{2}{c}{MixVPR} & \multicolumn{2}{c}{MegaLoc} \\
\cmidrule(lr){2-3} \cmidrule(lr){4-5} \cmidrule(lr){6-7} \cmidrule(lr){8-9}
 & Diff. & 95\% interval & Diff. & 95\% interval & Diff. & 95\% interval & Diff. & 95\% interval \\
\midrule
Night & +0.321 & +0.155, +0.488 & +0.171 & +0.014, +0.340 & +0.016 & +0.005, +0.028 & 0.000 & 0.000, 0.000 \\
Snow & +0.002 & 0.000, +0.006 & +0.120 & +0.026, +0.244 & +0.001 & 0.000, +0.004 & +0.003 & 0.000, +0.007 \\
Rain & \ensuremath{-}0.090 & \ensuremath{-}0.220, \ensuremath{-}0.005 & +0.002 & 0.000, +0.006 & 0.000 & 0.000, 0.000 & 0.000 & 0.000, 0.000 \\
Seasonal & \ensuremath{-}0.007 & \ensuremath{-}0.020, +0.001 & \ensuremath{-}0.055 & \ensuremath{-}0.130, 0.000 & 0.000 & 0.000, 0.000 & 0.000 & 0.000, 0.000 \\
\bottomrule
\end{tabularx}
\end{table*}

\subsection{Night in falling snow}\label{sec:res-snow}

\begin{figure*}[!t]
\centering
\includegraphics[width=\textwidth]{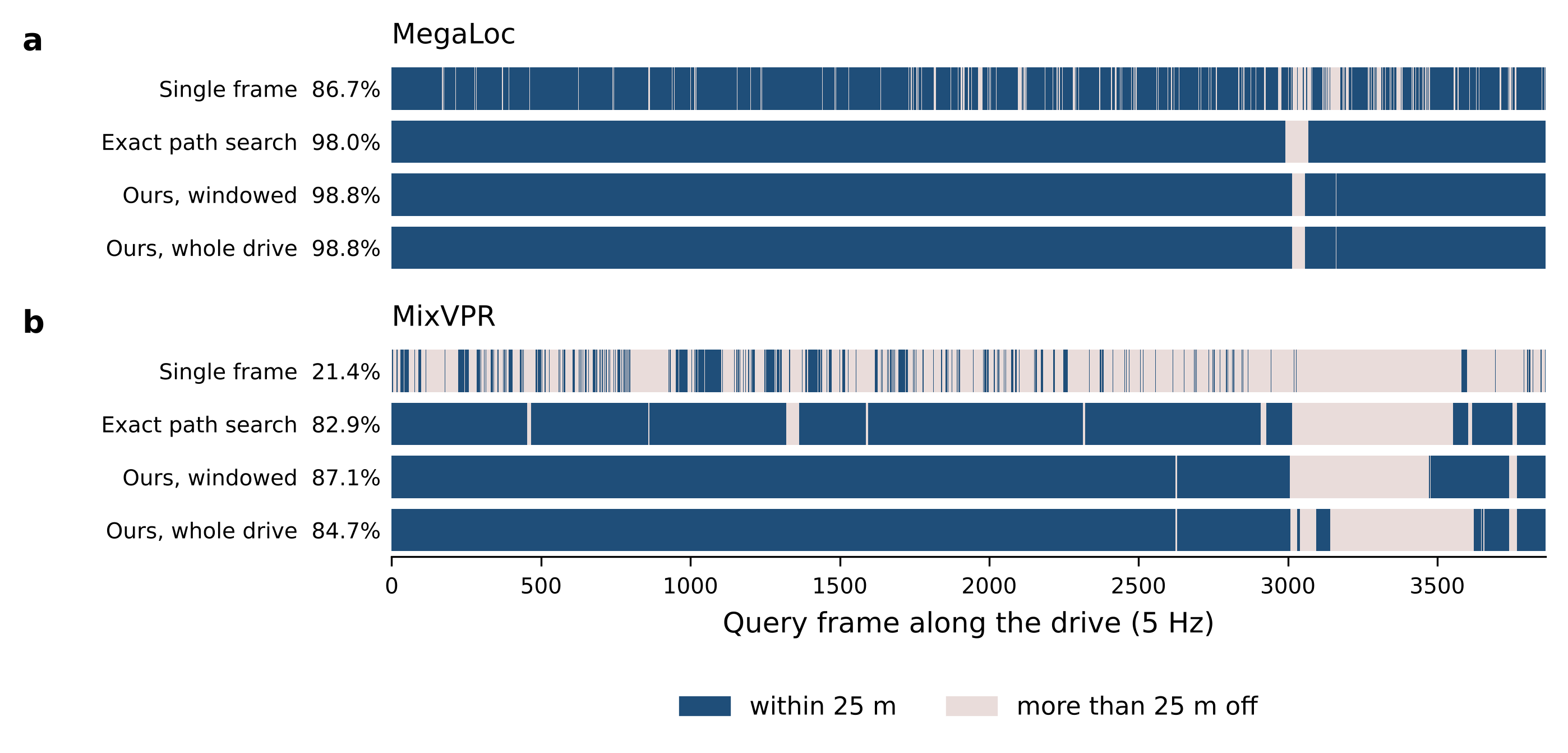}
\caption{Night in falling snow on the Industrial route (2024-12-23, 17:18), against a sunny drive of the same route. Each strip shows the query frames in drive order, dark where the match lies within 25\,m of the true position and light where it does not, for (a) MegaLoc and (b) MixVPR; percentages are the share within 25\,m.}
\label{fig:snow}
\end{figure*}

Screening found that long-term change alone does not defeat MegaLoc: both Glen Shields drives recorded three and a half to four years after the reference reach 1.000 from single frames (Table~\ref{tab:screen}). Darkness with falling snow does, increasingly as the evening goes on: 0.997 overcast, 0.992 at dusk, 0.934 and 0.867 in the two night drives. We evaluated both night drives in full (Table~\ref{tab:snow}). Sequence alignment is needed even with MegaLoc: single frames place 93.4\% and 86.7\% of frames within 25\,m, the path search 99.4\% and 98.0\%, and ours 99.8\% and 98.8\%, the same in both configurations; its lead over the path search is under one point (intervals 0.0 to +1.0 and 0.0 to +2.0). With MixVPR, single frames place only 33.6\% and 21.4\%; the exact alignments lift this to 95.0\% and 82.9\% (path search) and 91.3\% and 84.7\% (ours). Neither leads: both intervals include zero ($-$13.0 to +3.5 and $-$1.6 to +4.4). \rev{The earlier windowed version was ahead on 17:18 (+4.2 points, +0.6 to +7.5); the whole-drive version is not.} On 17:18 all lose the same stretch of about 500 frames (Fig.~\ref{fig:snow}). \rev{HOG remains far from usable, but the whole-drive alignment raises it from 7.7\% and 6.4\% (path search) to 30.7\% and 29.1\% (intervals +9.5 to +40.5 and +6.7 to +45.9), the largest change in this paper.} Two drives of one evening on one route show that such failures occur, not how often.

\rev{The overcast (16:27) and dusk (16:44) drives of the same evening complete the progression (Table~\ref{tab:dusk}). With MegaLoc and MixVPR every exact alignment places at least 98\% of frames, and the path search is slightly ahead with MixVPR, by at most 1.9 points (at dusk, interval $-$5.2 to 0.0). With HOG alignment lifts single-frame accuracy from 62\% and 29\% to 97\% and 92\%; at dusk ours is 5.9 points ahead of the path search, with an interval that includes zero ($-$5.1 to +22.9).}

\begin{table}[!t]
\centering
\small
\caption{Screening with MegaLoc: single-frame accuracy within 25\,m. Industrial queries against a sunny Industrial drive with snow on the ground (2024-12-05); Glen Shields queries against the April 2021 reference.}
\label{tab:screen}
\begin{tabularx}{\textwidth}{>{\raggedright\arraybackslash}p{0.16\textwidth}YYY}
\toprule
Route & Query drive & Frames & MegaLoc, single frame \\
\midrule
Industrial & 2024-12-23 16:27, overcast, falling snow & 3{,}227 & 0.997 \\
Industrial & 2024-12-23 16:44, dusk, falling snow & 3{,}328 & 0.992 \\
Industrial & 2024-12-23 17:01, night, falling snow & 3{,}615 & 0.934 \\
Industrial & 2024-12-23 17:18, night, falling snow & 3{,}864 & 0.867 \\
Glen Shields & 2024-12-03, sun & 4{,}168 & 1.000 \\
Glen Shields & 2025-02-15, falling snow & 5{,}112 & 1.000 \\
Glen Shields & 2021-09-14, night (control) & 4{,}224 & 0.903 \\
\bottomrule
\end{tabularx}
\end{table}

\begin{table*}[!t]
\centering
\small
\caption{Night in falling snow: Boreas Industrial drives of 2024-12-23 starting 17:01 (3{,}615 frames) and 17:18 (3{,}864 frames), against a sunny drive of the same route with snow on the ground (2024-12-05). Accuracy within 25\,m; every query frame has a reference frame within 25\,m. Last row: 95\% interval of the paired difference, our whole-drive alignment minus the exact path search, from resampling 500\,m route segments (11 per drive, 5{,}000 draws).}
\label{tab:snow}
\setlength{\tabcolsep}{3pt}
\begin{tabularx}{\textwidth}{>{\raggedright\arraybackslash}p{0.26\textwidth}YYYYYY}
\toprule
Method & \multicolumn{2}{c}{MegaLoc} & \multicolumn{2}{c}{MixVPR} & \multicolumn{2}{c}{HOG} \\
\cmidrule(lr){2-3} \cmidrule(lr){4-5} \cmidrule(lr){6-7}
 & 17:01 & 17:18 & 17:01 & 17:18 & 17:01 & 17:18 \\
\midrule
Single frame & 0.934 & 0.867 & 0.336 & 0.214 & 0.059 & 0.055 \\
Single frame + route prior & 0.952 & 0.899 & 0.499 & 0.368 & 0.105 & 0.119 \\
Exact path search & 0.994 & 0.980 & 0.950 & 0.829 & 0.077 & 0.064 \\
Ours, windowed (earlier version) & 0.998 & 0.988 & 0.930 & 0.871 & 0.062 & 0.098 \\
Ours, whole drive & 0.998 & 0.988 & 0.913 & 0.847 & 0.307 & 0.291 \\
\midrule
Whole drive $-$ path, 95\% interval & 0.000, +0.010 & 0.000, +0.020 & \ensuremath{-}0.130, +0.035 & \ensuremath{-}0.016, +0.044 & +0.095, +0.405 & +0.067, +0.459 \\
\bottomrule
\end{tabularx}
\end{table*}

\rev{\begin{table*}[!t]
\centering
\small
\caption{The earlier drives of the same evening: overcast (16:27, 3{,}227 frames) and dusk (16:44, 3{,}328 frames), both in falling snow, against the same reference. Accuracy within 25\,m; last row as in Table~\ref{tab:snow}.}
\label{tab:dusk}
\setlength{\tabcolsep}{3pt}
\begin{tabularx}{\textwidth}{>{\raggedright\arraybackslash}p{0.26\textwidth}YYYYYY}
\toprule
Method & \multicolumn{2}{c}{MegaLoc} & \multicolumn{2}{c}{MixVPR} & \multicolumn{2}{c}{HOG} \\
\cmidrule(lr){2-3} \cmidrule(lr){4-5} \cmidrule(lr){6-7}
 & 16:27 & 16:44 & 16:27 & 16:44 & 16:27 & 16:44 \\
\midrule
Single frame & 0.997 & 0.992 & 0.931 & 0.825 & 0.623 & 0.291 \\
Single frame + route prior & 0.997 & 0.993 & 0.945 & 0.872 & 0.808 & 0.445 \\
Exact path search & 1.000 & 1.000 & 0.999 & 1.000 & 0.966 & 0.859 \\
Ours, windowed (earlier version) & 1.000 & 1.000 & 0.995 & 0.981 & 0.970 & 0.867 \\
Ours, whole drive & 1.000 & 1.000 & 0.994 & 0.981 & 0.970 & 0.917 \\
\midrule
Whole drive $-$ path, 95\% interval & \ensuremath{-}0.001, 0.000 & 0.000, 0.000 & \ensuremath{-}0.014, 0.000 & \ensuremath{-}0.052, 0.000 & \ensuremath{-}0.002, +0.011 & \ensuremath{-}0.051, +0.229 \\
\bottomrule
\end{tabularx}
\end{table*}}

\rev{\subsection{Errors that matter for a fleet}\label{sec:res-fleet}

A fleet that uses these positions to geotag assets cares how far off the matches are, and how far the vehicle travels without a usable position (Table~\ref{tab:fleet}). Over the Glen Shields drives our alignment's median error with HOG is 2.7\,m, against 31\,m for the path search and 4.9\,m for the windowed version, and its 95th-percentile error is 108\,m against 122\,m and 156\,m. The longest stretch of the night drive with no match within 25\,m shrinks with HOG from 1{,}360\,m (path search) and 1{,}116\,m (windowed) to 909\,m. With ResNet-101 it shrinks from 1{,}933\,m and 2{,}297\,m to 1{,}562\,m. With MixVPR and MegaLoc median errors are 1.4--1.8\,m for every exact alignment. On the Industrial 17:01 drive with HOG the longest stretch shrinks from 2{,}943\,m to 1{,}736\,m. Stretches of a kilometre or more without a position remain at night with weak descriptors.

\begin{table*}[!t]
\centering
\footnotesize
\caption{Errors that matter for a fleet, Glen Shields. Accuracy within 5, 10 and 25\,m and the median and 95th-percentile position error: means over the four queries and three references (an unmatched frame counts as an infinite error). Longest failure: the longest run of consecutive night-drive frames more than 25\,m off, measured along the reference route and averaged over the three references; a single failed frame has length zero.}
\label{tab:fleet}
\setlength{\tabcolsep}{3pt}
\begin{tabularx}{\textwidth}{>{\raggedright\arraybackslash}p{0.14\textwidth}>{\raggedright\arraybackslash}p{0.22\textwidth}YYYYYY}
\toprule
 & & \multicolumn{3}{c}{Accuracy within} & \multicolumn{2}{c}{Error (m)} & Longest failure \\
\cmidrule(lr){3-5} \cmidrule(lr){6-7}
Descriptor & Method & 5\,m & 10\,m & 25\,m & median & 95th pct. & at night (m) \\
\midrule
HOG & Single frame & 0.398 & 0.408 & 0.421 & 429 & 1{,}943 & 3{,}070 \\
 & Exact path search & 0.717 & 0.755 & 0.795 & 31 & 122 & 1{,}360 \\
 & Ours, windowed & 0.757 & 0.814 & 0.851 & 4.9 & 156 & 1{,}116 \\
 & Ours, whole drive & 0.780 & 0.845 & 0.888 & 2.7 & 108 & 909 \\
\addlinespace
ResNet-101 & Single frame & 0.170 & 0.212 & 0.260 & 375 & 1{,}356 & 2{,}349 \\
 & Exact path search & 0.484 & 0.599 & 0.697 & 43 & 255 & 1{,}933 \\
 & Ours, windowed & 0.564 & 0.701 & 0.763 & 39 & 264 & 2{,}297 \\
 & Ours, whole drive & 0.600 & 0.750 & 0.822 & 22 & 162 & 1{,}562 \\
\addlinespace
MixVPR & Single frame & 0.790 & 0.824 & 0.844 & 41 & 474 & 228 \\
 & Exact path search & 0.904 & 0.962 & 0.994 & 1.5 & 7.0 & 41 \\
 & Ours, windowed & 0.924 & 0.980 & 0.998 & 1.4 & 5.5 & 25 \\
 & Ours, whole drive & 0.925 & 0.980 & 0.998 & 1.4 & 5.5 & 25 \\
\addlinespace
MegaLoc & Single frame & 0.864 & 0.954 & 0.982 & 2.0 & 34 & 21 \\
 & Exact path search & 0.893 & 0.976 & 0.998 & 1.8 & 6.0 & 17 \\
 & Ours, windowed & 0.898 & 0.984 & 1.000 & 1.8 & 5.7 & 0.0 \\
 & Ours, whole drive & 0.898 & 0.984 & 1.000 & 1.8 & 5.7 & 0.0 \\
\bottomrule
\end{tabularx}
\end{table*}}

\subsection{Runtime}\label{sec:res-runtime}

\rev{Aligning one drive with the whole-drive solution takes 1.7--7.9\,s on two CPU threads, including the cost matrix, against 4.9--8.8\,s for the windowed version and 2.0--8.6\,s for the path search (Table~\ref{tab:runtime}; means over twelve pairs and three repeats). Solving each stage over the whole drive is faster than solving it in windows. Averaged over the four descriptors, the two alignment stages take 0.86\,s instead of 3.39\,s, and matching time falls by 38\%: by 65\% and 67\% for HOG and ResNet-101, and by 18\% and 9\% for MixVPR and MegaLoc, whose time is dominated by the cost matrix (80\% of the whole-drive time overall, 89\% for MegaLoc). The whole-drive solution is faster than the windowed one on 44 of the 48 pairs and than the path search on 30. Peak process memory changes by less than 0.4\%.} For a drive of about 4{,}300 frames, descriptor extraction takes far longer than any matcher: from about 14\,min for HOG to about 2\,h for MegaLoc on two CPU threads, or about 3\,min for MegaLoc on a T4 GPU (44\,ms per frame). Matching is therefore a small part of the cost of localising a drive, whichever matcher is used.

\begin{table*}[!t]
\centering
\footnotesize
\caption{Matching time per query drive (s), on two threads of a 2.2\,GHz Intel Xeon; it includes computing the cosine cost matrix but not descriptor extraction. \rev{Path search and our two versions: mean $\pm$ standard deviation over the twelve Glen Shields pairs and three repeats (36 runs per cell), with the coarse and fine stages of our versions given separately (wind.: windowed).} $^{a}$One earlier run per pair on the same machine type, mean over the twelve pairs. $^{b}$End to end on two threads of an AMD EPYC 7B12 CPU, so not comparable with the rows above.}
\label{tab:runtime}
\begin{tabularx}{\textwidth}{>{\raggedright\arraybackslash}p{0.36\textwidth}YYYY}
\toprule
Method & HOG & ResNet-101 & MixVPR & MegaLoc \\
\midrule
Single frame$^{a}$ & 0.9 & 1.6 & 3.2 & 6.1 \\
Single frame + route prior$^{a}$ & 1.0 & 1.6 & 3.3 & 6.2 \\
SeqSLAM$^{a}$ & 10.5 & 11.5 & 12.4 & 15.7 \\
SeqSLAM + route prior$^{a}$ & 9.7 & 10.8 & 12.0 & 14.4 \\
Min-cut, 2018 formulation$^{a}$ & 2.2 & 3.6 & 3.8 & 6.7 \\
\midrule
Exact path search & 2.0\,$\pm$\,0.5 & 2.8\,$\pm$\,0.6 & 4.5\,$\pm$\,1.1 & 8.6\,$\pm$\,1.9 \\
Ours, windowed & 4.9\,$\pm$\,2.6 & 8.1\,$\pm$\,3.7 & 5.5\,$\pm$\,1.5 & 8.8\,$\pm$\,1.6 \\
Ours, whole drive & 1.7\,$\pm$\,0.4 & 2.7\,$\pm$\,0.8 & 4.5\,$\pm$\,1.0 & 7.9\,$\pm$\,1.3 \\
\quad coarse stage, wind.\,/\,whole & 3.07\,/\,0.53 & 4.60\,/\,0.55 & 1.07\,/\,0.57 & 0.89\,/\,0.54 \\
\quad fine stage, wind.\,/\,whole & 0.91\,/\,0.29 & 1.53\,/\,0.31 & 0.72\,/\,0.32 & 0.76\,/\,0.31 \\
Peak memory, whole drive, MiB & 466 & 560 & 711 & 1025 \\
\midrule
Extraction, ms per frame$^{b}$ & 199 & 1{,}076 & 411 & 1{,}628 \\
\bottomrule
\end{tabularx}
\end{table*}

\section{Discussion and limitations}\label{sec:discussion}

\textbf{When to align.} With a foundation-model descriptor and ordinary conditions, single images are enough, and alignment adds at most a point or two. At night, and above all at night in falling snow, alignment recovers what the descriptor loses; with a mid-cost descriptor it is needed at night; with hand-crafted or generic features it does most of the work in every condition. Because matching costs seconds per drive while extraction costs minutes to hours, there is little reason not to align a drive that covers the whole route.

\textbf{Our alignment or the path search.} Neither exact alignment dominates; since both are exact within their bands, the choice is one of energy and search band, not of solver. Ours is better at night with HOG, ResNet-101 and MixVPR and in snow with ResNet-101; the path search is better in rain with HOG and in seasonal change with ResNet-101, and slightly ahead with MixVPR on the overcast, dusk and 17:01 drives in falling snow. With MegaLoc they are within a point.

\rev{\textbf{Whole drives, not windows.} Windows were a computational convenience of the max-flow solver. Because the energy is a chain, dynamic programming solves a whole drive exactly and faster, and the seams between windows were the main source of error under weak descriptors. The coarse stage carries the gain; over all 54 pairs the fine stage adds nothing measurable and might be dropped in a later version (Section~\ref{sec:res-window}), but we did not choose the configuration on these results.}

\textbf{The full-route assumption.} Coarse-to-fine centring assumes that the query and reference start and end at the same places. Buses and delivery rounds satisfy this; a vehicle joining a route midway does not. \rev{On queries covering 30, 50 or 70\% of the route, our alignment as implemented fails: it places 11--39\% of frames within 25\,m on average, below single-frame matching (43--97\%), while an exact path search with free start and end reaches 56--100\% (Table~\ref{tab:partial}). Letting the coarse stage search the whole reference with free ends recovers much of the loss with MegaLoc (96--99\%) and MixVPR (78--80\%) but not with HOG (27--38\%), and stays below the path search everywhere and below single frames with HOG and MixVPR.} For partial drives the path search is the method to use.

\textbf{Offline solution.} The alignment is solved over a whole drive, so it suits post-drive localisation, map maintenance and geotagging of observations more than real-time navigation.

\textbf{Protocol.} We defined the Glen Shields protocol ourselves; it has four queries, only one of them at night, each matched against three sunny references. The stress test rests on two night drives of one evening on a second route, one selected by screening and one added afterwards, with the overcast and dusk drives of the same evening as context. Settings were fixed on synthetic data or on a separate pair of sunny drives. \rev{The whole-drive configuration was adopted after a first comparison with the windowed version; we report all three configurations, and the intervals that compare them are follow-up analyses. Exactness holds within each stage's search band, not over every possible alignment.} The ablations in Appendix~\ref{app:ablation} vary one setting at a time from the fixed values; they were run after the evaluation and were not used to choose them.

\section{Conclusion}

\rev{Whole-drive alignment by minimising one chain energy exactly, at a coarse and then a fine resolution,} places a new drive of a repeated route on a stored drive in seconds on a CPU. How much it matters depends on the descriptor. With hand-crafted and generic features it does most of the work and is best at night; with a mid-cost learned descriptor it is needed at night; with a foundation-model descriptor single images suffice in ordinary conditions, but not at night in falling snow, where alignment recovers almost every frame. \rev{Solving whole drives rather than windows is both faster and, where images say least, much more accurate, because windows break the coarse alignment at their seams.} Since extraction, not matching, dominates the cost, aligning whole drives is a cheap safeguard for the conditions in which even the best descriptors fail. Measuring how often such conditions occur over more routes and nights, and extending the alignment to partial and online use, are the next steps.

\section*{CRediT authorship contribution statement}

\textbf{Saed Alqaraleh:} Investigation, Software, Data curation, Validation, Visualization. \textbf{A. H. Abdul Hafez:} Conceptualization, Methodology, Investigation, Software, Formal analysis, Writing -- original draft, Writing -- review \& editing.

\section*{Acknowledgements}
The alignment revisits an earlier preprint \cite{ref11}; we thank its co-authors, Nakul Agarwal and C. V. Jawahar, for that work.

\section*{Declaration of competing interest}

The authors declare that they have no known competing financial interests or personal relationships that could have appeared to influence the work reported in this paper.

\section*{Data availability}

Boreas is publicly available \cite{ref23}. The code, the evaluation protocol (drive lists, frame selection, settings) and the descriptor files derived from Boreas will be released in a public repository on publication.

\section*{Declaration of generative AI and AI-assisted technologies in the manuscript preparation process}

During the preparation of this work the authors used Claude (Anthropic) to draft and edit the text, to prepare figures, and to help specify and check the analyses. After using this tool, the authors reviewed and edited the content as needed and take full responsibility for the content of the published article.

\section*{Funding}

This work was supported by the Deanship of Scientific Research, Vice Presidency for Graduate Studies and Scientific Research, King Faisal University, Saudi Arabia.

\appendix
\section{Ablations}\label{app:ablation}

\rev{Coarse-to-fine centring is essential (Table~\ref{tab:3}). Without it, accuracy falls to 0.38--0.43 on Glen Shields and 0.21--0.31 on Industrial, whatever the descriptor. A smoothness weight below the base value lowers accuracy, most with HOG and ResNet-101 (0.811 and 0.703 at $\eta = 0.01$, against 0.878 and 0.808); above it, accuracy changes by at most 1.3 points. The fine band $K$ changes accuracy by at most 1.2 points, and coarse alignment alone stays within 1.2 points of the base everywhere.

The coarse settings trade descriptors against each other. A coarse factor of 2 helps HOG and ResNet-101 on Glen Shields (0.878 to 0.932, 0.808 to 0.854) and HOG on Industrial (0.299 to 0.349), but costs MixVPR on Industrial (0.880 to 0.857). A narrower coarse band of 50 helps HOG (0.912 on Glen Shields, 0.406 on Industrial) and ResNet-101 (0.849), but costs MixVPR and MegaLoc on the Industrial night drives (0.880 to 0.823, 0.993 to 0.939). A wider band of 200, which the max-flow solver could not handle, lowers HOG and ResNet-101 (0.859 and 0.791; HOG on Industrial 0.122). No single setting is best for every descriptor; the base values, fixed before evaluation, are a compromise and were not changed after these results. The two windowed controls are 2.5 to 2.6 points below the base with HOG and ResNet-101 on Glen Shields and fail HOG on Industrial (0.080), but are 2.1 points above it with MixVPR on Industrial. The 2018 setting is below the base everywhere.}

\textbf{HOG in rain.} In the earlier windowed version, the loss to the path search in rain with HOG came from four stretches of 37 to 297 frames. In each, the alignment jumps ahead, by up to about 300 reference frames, and stalls on one reference frame until the query catches up, while the path search's median offset from the truth is 0 to 5 frames. A path limited to small forward steps cannot make such a jump; our energy, which only penalises changes of shift, can, when a far-ahead reference frame matches a run of rainy frames well. \rev{The whole-drive version still trails the path search there, by 9.0 points with the April reference (Table~\ref{tab:pair}).}

\begin{table*}[!t]
\centering
\footnotesize
\caption{\rev{Ablation of the whole-drive alignment, one setting at a time from the base: accuracy within 25\,m, mean over the four Glen Shields queries against the April reference (GS) and over the two Industrial night drives in falling snow (Ind.; no ResNet-101 descriptors). The smoothness weight $\eta$ is varied at the fine stage; the coarse stage keeps $\eta = 0.1$.}}
\label{tab:3}
\setlength{\tabcolsep}{3pt}
\begin{tabularx}{\textwidth}{>{\raggedright\arraybackslash}p{0.33\textwidth}YYYYYYY}
\toprule
 & \multicolumn{2}{c}{HOG} & ResNet-101 & \multicolumn{2}{c}{MixVPR} & \multicolumn{2}{c}{MegaLoc} \\
\cmidrule(lr){2-3} \cmidrule(lr){4-4} \cmidrule(lr){5-6} \cmidrule(lr){7-8}
Setting & GS & Ind. & GS & GS & Ind. & GS & Ind. \\
\midrule
Base: $\eta = 0.1$, $K = 30$, $f = 3$, coarse band 100, whole drive & 0.878 & 0.299 & 0.808 & 0.999 & 0.880 & 1.000 & 0.993 \\
$\eta = 0.01$ & 0.811 & 0.212 & 0.703 & 0.984 & 0.831 & 0.999 & 0.992 \\
$\eta = 0.03$ & 0.836 & 0.255 & 0.750 & 0.997 & 0.876 & 1.000 & 0.990 \\
$\eta = 0.3$ & 0.880 & 0.311 & 0.813 & 0.999 & 0.880 & 1.000 & 0.993 \\
$\eta = 1.0$ & 0.880 & 0.311 & 0.813 & 0.999 & 0.881 & 1.000 & 0.993 \\
$K = 10$ & 0.880 & 0.311 & 0.809 & 0.999 & 0.880 & 1.000 & 0.993 \\
$K = 20$ & 0.878 & 0.311 & 0.808 & 0.999 & 0.880 & 1.000 & 0.993 \\
$K = 50$ & 0.878 & 0.299 & 0.808 & 0.999 & 0.880 & 1.000 & 0.993 \\
Coarse factor 2 & 0.932 & 0.349 & 0.854 & 0.999 & 0.857 & 1.000 & 0.994 \\
Coarse factor 5 & 0.862 & 0.213 & 0.779 & 0.997 & 0.759 & 1.000 & 0.986 \\
Coarse band 50 & 0.912 & 0.406 & 0.849 & 0.997 & 0.823 & 0.999 & 0.939 \\
Coarse band 200 & 0.859 & 0.122 & 0.791 & 0.999 & 0.880 & 1.000 & 0.993 \\
No coarse-to-fine centring & 0.393 & 0.205 & 0.379 & 0.431 & 0.282 & 0.434 & 0.311 \\
Coarse alignment only (D4) & 0.880 & 0.311 & 0.813 & 0.999 & 0.881 & 1.000 & 0.992 \\
Windowed coarse, whole-drive fine & 0.852 & 0.080 & 0.783 & 0.999 & 0.901 & 1.000 & 0.993 \\
Windowed coarse and fine (earlier version) & 0.852 & 0.080 & 0.782 & 0.999 & 0.901 & 1.000 & 0.993 \\
2018 setting ($\eta = 0.01$, $f = 5$, coarse band 60) & 0.807 & 0.231 & 0.729 & 0.984 & 0.718 & 0.999 & 0.991 \\
\bottomrule
\end{tabularx}
\end{table*}

\section{Partial routes}\label{app:partial}

\begin{table*}[!t]
\centering
\footnotesize
\caption{Partial-route queries: contiguous blocks of 30, 50 or 70\% of each Glen Shields query (from its start, middle or end) matched against the full April reference, no route prior; accuracy within 25\,m, mean over 12 blocks per cell. \rev{``As implemented'' keeps the proportional diagonal and the $\pm$100-frame coarse band, which assume a full route; the exploratory free-end variant lets the coarse stage search the whole reference with no endpoint constraint, with all other settings unchanged.}}
\label{tab:partial}
\setlength{\tabcolsep}{3pt}
\begin{tabularx}{\textwidth}{>{\raggedright\arraybackslash}p{0.31\textwidth}YYYYYYYYY}
\toprule
 & \multicolumn{3}{c}{HOG} & \multicolumn{3}{c}{MixVPR} & \multicolumn{3}{c}{MegaLoc} \\
\cmidrule(lr){2-4} \cmidrule(lr){5-7} \cmidrule(lr){8-10}
Method & 30\% & 50\% & 70\% & 30\% & 50\% & 70\% & 30\% & 50\% & 70\% \\
\midrule
Single frame & 0.476 & 0.434 & 0.440 & 0.850 & 0.833 & 0.833 & 0.973 & 0.971 & 0.972 \\
SeqSLAM & 0.512 & 0.473 & 0.479 & 0.878 & 0.861 & 0.861 & 0.994 & 0.994 & 0.995 \\
Path search, free ends & 0.705 & 0.622 & 0.559 & 0.994 & 0.995 & 0.995 & 0.999 & 1.000 & 1.000 \\
Ours, whole drive, as implemented & 0.110 & 0.157 & 0.293 & 0.128 & 0.200 & 0.371 & 0.136 & 0.233 & 0.385 \\
Ours, free-end coarse stage (exploratory) & 0.377 & 0.307 & 0.273 & 0.797 & 0.781 & 0.777 & 0.990 & 0.962 & 0.992 \\
Ours, windowed (earlier version) & 0.114 & 0.159 & 0.295 & 0.129 & 0.195 & 0.375 & 0.133 & 0.235 & 0.387 \\
\bottomrule
\end{tabularx}
\end{table*}

\rev{\section{Segment length}\label{app:blocks}

\begin{table*}[!t]
\centering
\footnotesize
\caption{Sensitivity to the resampled segment length: 95\% intervals of the paired difference, our whole-drive alignment minus the exact path search, April reference, with 250, 500 and 1{,}000\,m route segments (5{,}000 draws each). Italics: the interval falls on a different side of zero, or stops including it, compared with 500\,m. MixVPR and MegaLoc keep their classification at every length.}
\label{tab:blk}
\setlength{\tabcolsep}{2.5pt}
\begin{tabularx}{\textwidth}{>{\raggedright\arraybackslash}p{0.1\textwidth}YYYYYY}
\toprule
Query & \multicolumn{3}{c}{HOG} & \multicolumn{3}{c}{ResNet-101} \\
\cmidrule(lr){2-4} \cmidrule(lr){5-7}
 & 250\,m & 500\,m & 1{,}000\,m & 250\,m & 500\,m & 1{,}000\,m \\
\midrule
Night & +0.179, +0.475 & +0.155, +0.488 & +0.126, +0.515 & +0.044, +0.297 & +0.014, +0.340 & \textit{\ensuremath{-}0.031, +0.345} \\
Snow & \ensuremath{-}0.001, +0.006 & 0.000, +0.006 & 0.000, +0.005 & +0.040, +0.226 & +0.026, +0.244 & +0.022, +0.259 \\
Rain & \ensuremath{-}0.191, \ensuremath{-}0.012 & \ensuremath{-}0.220, \ensuremath{-}0.005 & \ensuremath{-}0.218, \ensuremath{-}0.009 & 0.000, +0.007 & 0.000, +0.006 & \textit{0.000, +0.006} \\
Seasonal & \ensuremath{-}0.021, +0.001 & \ensuremath{-}0.020, +0.001 & \ensuremath{-}0.021, +0.001 & \textit{\ensuremath{-}0.117, \ensuremath{-}0.008} & \ensuremath{-}0.130, 0.000 & \textit{\ensuremath{-}0.122, \ensuremath{-}0.001} \\
\bottomrule
\end{tabularx}
\end{table*}}

\section{Supplementary table}
\begin{table*}[!t]
\centering
\small
\caption{Accuracy within 25\,m, April reference, with 95\% intervals from resampling 500\,m route segments (1{,}000 draws) for each method separately. Intervals are omitted where every draw gives 1.000.}
\label{tab:s1}
\setlength{\tabcolsep}{3pt}
\begin{tabularx}{\textwidth}{>{\raggedright\arraybackslash}p{0.11\textwidth}>{\raggedright\arraybackslash}p{0.07\textwidth}YYYY}
\toprule
Descriptor & Query & Ours, whole drive & Ours, windowed & Exact path search & SeqSLAM + route prior \\
\midrule
HOG & night & 0.624 [0.444, 0.810] & 0.569 [0.390, 0.752] & 0.303 [0.193, 0.433] & 0.213 [0.181, 0.242] \\
HOG & snow & 0.991 [0.976, 1.000] & 0.991 [0.976, 1.000] & 0.989 [0.974, 1.000] & 0.962 [0.935, 0.986] \\
HOG & rain & 0.906 [0.771, 0.991] & 0.858 [0.708, 0.968] & 0.996 [0.991, 0.999] & 0.777 [0.674, 0.869] \\
HOG & seasonal & 0.992 [0.977, 1.000] & 0.992 [0.977, 1.000] & 0.999 [0.995, 1.000] & 0.795 [0.727, 0.861] \\
ResNet-101 & night & 0.375 [0.199, 0.564] & 0.277 [0.096, 0.463] & 0.205 [0.088, 0.330] & 0.127 [0.068, 0.177] \\
ResNet-101 & snow & 0.922 [0.846, 0.986] & 0.922 [0.846, 0.986] & 0.803 [0.683, 0.912] & 0.454 [0.351, 0.556] \\
ResNet-101 & rain & 1.000 [0.999, 1.000] & 1.000 [0.999, 1.000] & 0.997 [0.993, 1.000] & 0.758 [0.657, 0.844] \\
ResNet-101 & seasonal & 0.934 [0.859, 0.990] & 0.929 [0.849, 0.990] & 0.989 [0.977, 0.998] & 0.666 [0.564, 0.755] \\
MixVPR & night & 0.995 [0.986, 1.000] & 0.995 [0.986, 1.000] & 0.980 [0.960, 0.995] & 0.688 [0.615, 0.755] \\
MixVPR & snow & 1.000 & 1.000 & 0.999 [0.996, 1.000] & 0.995 [0.989, 1.000] \\
MixVPR & rain & 1.000 & 1.000 & 1.000 & 1.000 \\
MixVPR & seasonal & 1.000 & 1.000 & 1.000 & 1.000 \\
MegaLoc & night & 1.000 & 1.000 & 1.000 & 0.988 [0.978, 0.995] \\
MegaLoc & snow & 1.000 & 1.000 & 0.997 [0.993, 1.000] & 0.998 [0.994, 1.000] \\
MegaLoc & rain & 1.000 & 1.000 & 1.000 & 1.000 \\
MegaLoc & seasonal & 1.000 & 1.000 & 1.000 & 1.000 \\
\bottomrule
\end{tabularx}
\end{table*}
\bibliographystyle{elsarticle-num}
\bibliography{refs}
\end{document}